%% file: main.tex
\documentclass[11pt]{article}
\usepackage[final]{acl}
\usepackage{times}
\usepackage{latexsym}
\usepackage[T1]{fontenc}
\usepackage[utf8]{inputenc}
\usepackage{microtype}
\IfFileExists{inconsolata.sty}{\usepackage{inconsolata}}{}
\usepackage{graphicx}
\graphicspath{{figures/}}
\usepackage{amsmath,amssymb,booktabs,array,tabularx}
\usepackage{newfloat}
\usepackage[capitalize,noabbrev]{cleveref}
\definecolor{linkblue}{HTML}{000099}
\hypersetup{colorlinks=true,allcolors=linkblue}

\newcommand{\tableBody}{\fontsize{10}{12}\selectfont}
\newcommand{\denseTable}{\fontsize{9}{11}\selectfont}

\newcolumntype{P}[1]{>{\raggedright\arraybackslash}p{#1}}
\newcolumntype{L}{>{\raggedright\arraybackslash}X}
\DeclareFloatingEnvironment[fileext=loa,name=Algorithm,placement=tbp]{algorithm}

\title{VideoAHE: Annotation-Free Harness Evolution\\for Multi-Task Video Understanding}
\author{%
  Wenhao Zhang$^{1,*}$\quad Jiaqi Ma$^{2,*}$\quad
  Yuxuan Chen$^{1}$\quad
  Kuanwei Lin$^{1}$\quad Ge Li$^{1,\dagger}$\\[3pt]
  \normalsize $^{1}$School of Electronic and Computer Engineering, Peking University\\
  \normalsize $^{2}$Southern University of Science and Technology\\[2pt]
  \small $^{*}$Equal contribution.\qquad $^{\dagger}$Corresponding author.%
}

\begin{document}
\maketitle
\input{sections/abstract}
\input{sections/introduction}
\input{sections/related_work}
\input{sections/videoahe}
\input{sections/experiments}
\input{sections/conclusion}

\clearpage

\input{sections/limitations}

\bibliography{custom}


\end{document}

%% file: sections/abstract.tex
\begin{abstract}
The performance of multimodal large language model (MLLM) systems on video understanding depends on both the model and its harness.
Recent work employs a coding agent to iteratively propose, evaluate, and retain harness variants.
However, current methods face three limitations: overfitting to a single pre-selected dataset, yielding dataset-specific rather than generalizable gains; lacking prior knowledge to navigate vast search spaces and open-world exploration; and retaining revisions whenever repairs outnumber regressions, regardless of actual capability gains.
To address these issues, we propose VideoAHE, a framework that evolves video harnesses directly from unannotated videos.
For video question answering, temporal grounding, and retrieval, it automatically generates and verifies evidence-grounded tasks from raw videos.
Evolution then proceeds in two stages: an exploration stage actively interacts with the open world, examining the impact of individual component modifications before committing to an evolution direction, and an evolution stage retains a revision only if it passes newly generated validation tasks.
Across all three tasks, the evolved harnesses consistently outperform their seeds on multiple external benchmarks never used during evolution, under a cumulative input-token budget matched to the seeds.
These results demonstrate the effectiveness and generalizability of VideoAHE for harness evolution.
\end{abstract}

%% file: sections/introduction.tex
\section{Introduction}
\label{sec:intro}

Multimodal large language models (MLLMs) have advanced rapidly in video understanding, yet their performance depends not only on the model itself but also on its \emph{harness}: the executable program around a frozen model that decides which frames it observes, how evidence is retrieved and stored, which tools are invoked, and how intermediate outputs are composed into a final prediction.
Existing video systems typically rely on manually engineered harnesses, such as query-aware keyframe selection~\citep{tang2025aks} or agents that coordinate tool use through hierarchical memory~\citep{yin2026videoarm}.
Designing such harnesses by hand, however, is laborious: task-relevant evidence is sparse and temporally dispersed, fine-grained details are easily lost under limited visual budgets, and the coupled stages of sampling, retrieval, memory, and reasoning interact in ways that are difficult to anticipate.
Because harness design is itself an optimization problem, recent work automates it with a coding agent that iteratively proposes harness variants, evaluates them end to end, and retains those that improve a target metric~\citep{lee2026metaharness,zhang2025dgm,zhang2026hyperagents}.
This paradigm has since been extended to video understanding~\citep{xu2026videoharnessrsi,cui2026metavideoagent}.

\begin{figure}[!t]
\centering
\includegraphics[width=\columnwidth]{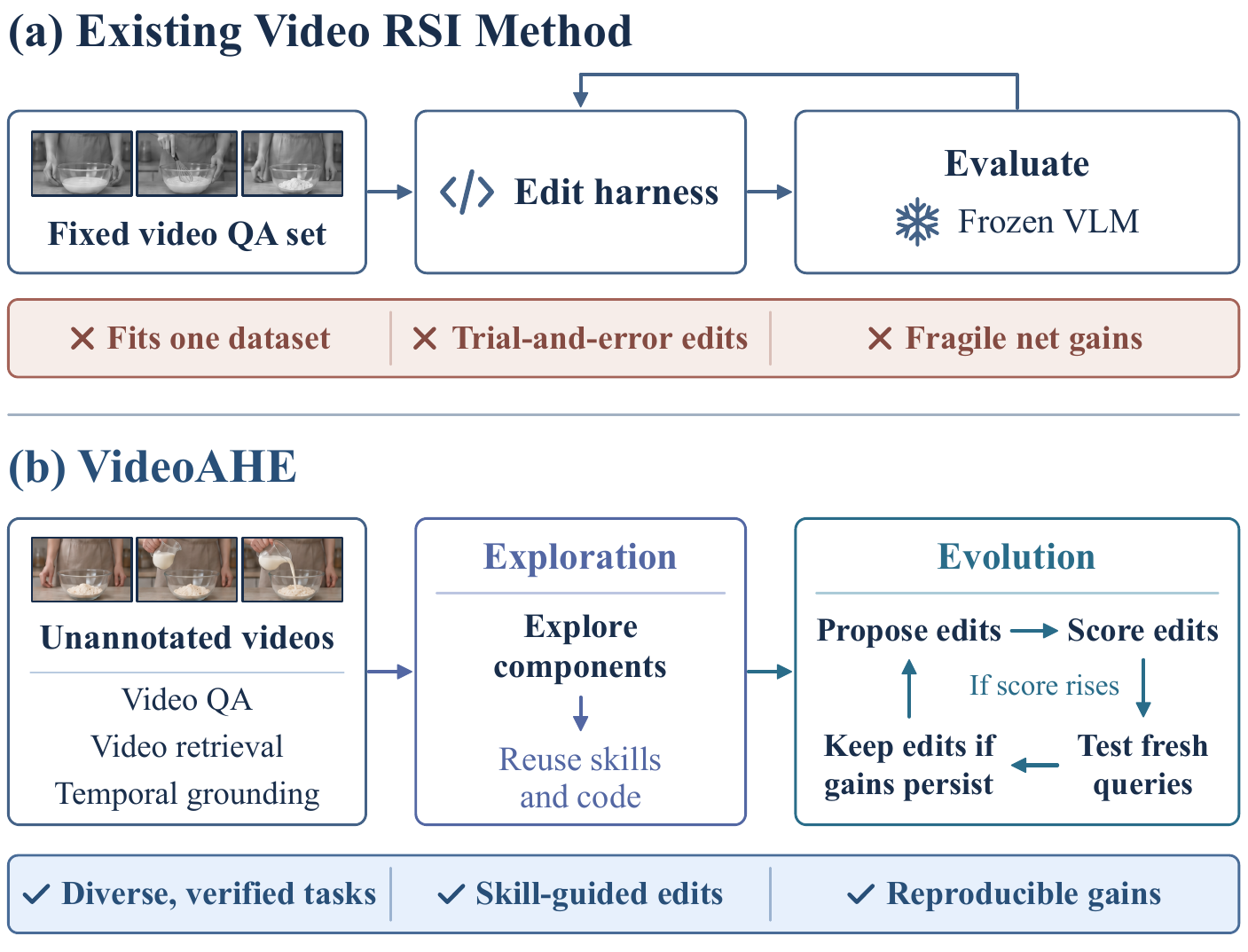}
\caption{VideoAHE versus existing video harness evolution. Diverse, verified tasks reduce dependence on a fixed benchmark; component exploration produces reusable skills and code; fresh-task validation checks whether candidate gains persist on unseen queries.}
\label{fig:intro}
\end{figure}

Despite this progress, current methods for evolving video harnesses still face three problems, illustrated in \cref{fig:intro}.
First, they typically drive evolution by accuracy on a single pre-selected dataset that is evaluated repeatedly, so the proposer gradually tailors the harness to its particular videos and question styles, yielding gains that fail to transfer to unseen data~\citep{lin2026vharnesssrsi}.
Second, without prior knowledge of useful mechanisms or open-world exploration of relevant methods and tools, the proposer lacks guidance on where to change.
It wastes compute on unproductive directions and may abandon promising ideas after early failures, yielding suboptimal or structurally redundant harnesses.
Third, a revision may solve previously failed questions while failing on questions the parent answered correctly.
A higher score on a fixed task set may reflect chance rather than a real capability improvement.
Accepting revisions on this basis can accumulate ineffective changes, increasing harness complexity and token consumption.
These challenges raise a central question. \emph{How can we evolve video harnesses while reducing overfitting, making better use of the search budget, and judging more reliably which revisions merit acceptance?}

To address these problems, we propose VideoAHE, a framework that evolves video harnesses from unannotated videos rather than from an existing benchmark.
Starting from a pool of videos spanning diverse durations and content types, a \emph{questioner} agent first constructs task-authoring and review pipelines tailored to the characteristics of the pool, and then executes them to produce evidence-grounded tasks for video question answering, temporal grounding, and retrieval.
The questioner writes diverse queries from visual evidence, asking about brief actions or relationships across scenes in video question answering, specifying events to localize in temporal grounding, and describing details that distinguish the target video from similar clips in retrieval.
This gives the proposer feedback across different video and question types, reducing the risk of tailoring the harness to the video or question patterns of a single benchmark.
Evolution then proceeds in two stages.
In the exploration stage, the proposer starts from a seed harness, draws ideas from open-world exploration, and freely probes how modifying individual components changes behavior on the generated tasks, building prior knowledge of which mechanisms are worth pursuing before formal evolution begins.
During evolution, the questioner generates pairs of fresh queries for each qualifying repair on the fixed set.
One query in each pair revisits the original visual evidence, and the other targets a similar event.
Regressions reduce the candidate's fixed-set gain but do not trigger new queries.
To qualify for promotion, the candidate must outperform its parent on both sets of fresh queries.

We evaluate each evolved harness on three external benchmarks for its respective task without further adaptation.
VideoAHE consistently outperforms the original seed harnesses across all nine benchmarks.
To account for differences in input-token budgets, we provide each seed with additional visual evidence such that its average input-token count per query approximately matches that of its evolved counterpart.
Even against these stronger baselines, VideoAHE improves question answering accuracy by 2.22--4.01 percentage points, temporal grounding mIoU by 2.50--4.25 points, and text-to-video retrieval Recall@1 by 4.40--4.82 points (\cref{fig:budget}).
Ablation studies on video question answering further show that removing component exploration consistently degrades performance across all three benchmarks, with the largest accuracy drop on each benchmark observed when access to open-world resources is disabled.
Moreover, omitting fresh-task validation improves accuracy on the fixed set of questions but degrades performance across all three external benchmarks, highlighting its role in promoting generalization.

We summarize our main contributions as follows.
\begin{itemize}
    \item We introduce VideoAHE, an annotation-free framework for automated harness evolution across three video understanding tasks: video question answering, temporal grounding, and text-to-video retrieval.
    \item We propose a two-stage search strategy that first explores individual components using open-world resources and subsequently evolves the full harness. We further introduce a paired-question generation scheme to assess whether performance gains on the same visual evidence generalize to similar evidence from a new event.
    \item We demonstrate that VideoAHE consistently outperforms its seed harnesses across all nine external benchmarks under comparable input-token budgets, without further adaptation.
\end{itemize}

%% file: sections/related_work.tex
\section{Related Work}
\label{sec:related}

\paragraph{Hand-designed video harnesses.}
For video question answering, harnesses select query-relevant keyframes~\citep{tang2025aks}, retrieve frames iteratively~\citep{wang2024videoagent}, or search hierarchical video memories~\citep{yin2026videoarm,yin2026haven,liu2026videotapestry}.
Temporal grounding methods localize events through interval proposals~\citep{zheng2024tfvtg}, temporal alignment~\citep{xu2026hitea}, confidence curves~\citep{li2026reze}, or adaptive routing~\citep{zhang2026dart}.
Text-to-video retrieval methods refine queries or rankings through simulated interaction~\citep{liang2023ivr}, event decomposition~\citep{dipta2025q2e}, rank fusion~\citep{eltahir2026vic}, or multi-agent query reformulation~\citep{shah2026vragent,wu2026adaptivet2v,zhang2026mavis}.
VideoAHE uses task-specific harnesses as seeds and automatically revises their code while keeping model weights frozen.

\paragraph{Harness evolution.}
For language tasks, coding agents optimize workflows~\citep{hu2025adas,zhang2025aflow}, code~\citep{zhang2025dgm}, context and skills~\citep{zhang2026ace,ye2026mce}, or entire executable harnesses~\citep{lee2026metaharness,lin2026ahe,zhang2026selfharness}.
To improve generalization, prior work regularizes edits~\citep{xia2026rrsi}, isolates transferable changes~\citep{wu2026modularrsi}, or tests candidates contrastively~\citep{xu2026harness2}.
Video harness evolution has been applied to question answering~\citep{xu2026videoharnessrsi,cui2026metavideoagent,luo2026videorsi} and temporal grounding~\citep{jia2026coevowhen}.
VideoEvoHarness~\citep{xu2026videoevoharness} jointly evolves a questioner and a solver from unlabeled videos.
VHarness-SRSI~\citep{lin2026vharnesssrsi} guides exploration through preliminary experiments and evaluates individual mechanisms before combining them.
VideoAHE evolves separate harnesses for all three tasks from a shared pool of unannotated videos.
For each qualifying repair, it generates paired queries targeting the original visual evidence and a similar event, requiring gains on both query sets before promoting a revision.

%% file: sections/videoahe.tex
\section{VideoAHE}
\label{sec:method}

\begin{figure*}[!t]
\centering
\includegraphics[width=\textwidth]{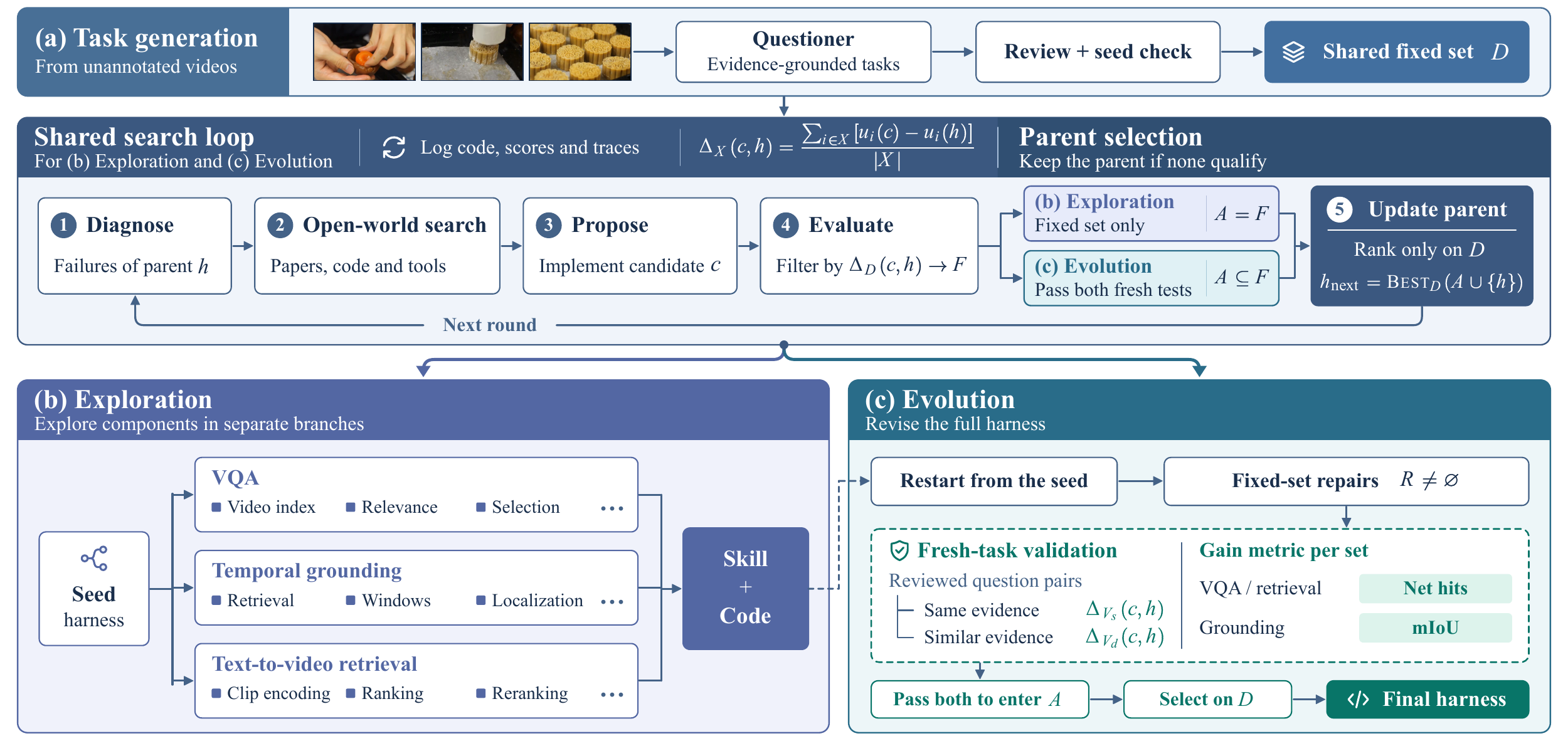}
\caption{Overview of VideoAHE. (a) Unannotated videos are converted into reviewed, evidence-grounded tasks. (b) Exploration tests harness components and produces a skill and reusable code. (c) Evolution reuses these results and validates candidate gains on fresh queries before updating the parent. Both stages consult open-world resources while keeping model weights frozen.}
\label{fig:overview}
\end{figure*}

VideoAHE evolves a harness around a frozen MLLM for each of three video understanding tasks (\cref{fig:overview}).
A \emph{questioner} turns unannotated videos into tasks that guide the search.
A \emph{proposer} draws on prior trials and open-world resources to explore individual components before evolving the full harness.
Both stages share a fixed set of questions. The second also tests promising revisions on fresh questions.

\subsection{Task Generation from Unannotated Videos}
\label{sec:task_gen}

\paragraph{Video pool.}
Our pool contains 320 unannotated videos of diverse content, ranging from a few seconds to over an hour.
We draw fixed questions from 240 videos and reserve 80 as additional sources for validation.
No source annotation or benchmark question is used.

\paragraph{Pipeline construction.}
A wrong label can reward a worse harness, while an easy question tells the proposer little about what to change.
The questioner tailors an authoring and review pipeline to each task. It inspects the video, identifies a plausible wrong answer and records the visual evidence that rules it out.

In video question answering, a distractor may describe what actually happened to another person.
When distant observations are needed, we withhold each in turn and check that a distractor remains plausible.
For temporal grounding, we inspect similar occurrences, mark the boundaries of each match, and specify whether to return one or both intervals.
For retrieval, we select clips as we write the queries.
Two clips may show the same people exchanging an object but differ in who hands it to whom.
We retain every confirmed match and require at least three visually similar alternatives that each violate a query condition.

\paragraph{Diversity.}
If a few salient frames answer most questions, the harness has little incentive to search across scenes.
We vary question type and evidence requirements. For video question answering, 210 of 400 items require separated observations and 70 require global coverage.
For grounding, we vary target length within two groups of 200 queries, split by video duration at 30 minutes.
Retrieval queries vary in length and event count over a shared gallery of 1,000 clips.

\paragraph{Review and quality testing.}
An independent reviewer first solves each question blind to the proposed answer, then checks the evidence.
We also test for shortcuts in the answer choices and compare independently annotated grounding boundaries.
We accept a set only if the seed's hit rate on all 400 questions falls in the target range.

\subsection{Two-Stage Harness Evolution}
\label{sec:two_stage}

\begin{algorithm}[!t]
\newcounter{ahestep}
\newcommand{\anote}[1]{\enspace\hfill\mbox{\textcolor{black!75}{\fontsize{8}{10}\selectfont\emph{#1}}}}
\newcommand{\astep}[2]{%
  \stepcounter{ahestep}%
  \hangindent=\dimexpr 1.8em+#1em\relax
  \makebox[1.2em][r]{\textcolor{black!65}{\arabic{ahestep}}}%
  \hspace*{.6em}\hspace*{#1em}#2\par}
\begin{tabular}{@{}p{\linewidth}@{}}
\toprule
\fontsize{9}{12}\selectfont\raggedright
\textbf{Input} Seed $h_0$, fixed set $D$, components $\mathcal B$\par
\astep{0}{$(u_0,\tau_0)\gets\textsc{Evaluate}_D(h_0)$, \enspace $\mathcal H\gets\{(h_0,u_0,\tau_0)\}$}
\smallskip
\textbf{Procedure} \textsc{Round}$(h,\text{scope},K)$\anote{both stages}\par
\astep{0}{$d\gets\textsc{Diagnose}(h,\textsc{Inspect}(\mathcal H))$}
\astep{0}{$E\gets\textsc{OpenWorldSearch}(d,\text{scope})$\anote{papers and code}}
\astep{0}{$P\gets\textsc{Propose}(h,d,E,\text{scope},K)$, \quad $F\gets\varnothing$}
\astep{0}{\textbf{for each} proposal $p\in P$ \textbf{do}}
\astep{1}{$c\gets\textsc{Implement}(h,p)$}
\astep{1}{$(u_c,\tau_c)\gets\textsc{Evaluate}_D(c)$}
\astep{1}{$\mathcal H\gets\mathcal H\cup\{(c,u_c,\tau_c)\}$}
\astep{1}{\textbf{if} $\Delta_D(c,h)\geq0.005$ \textbf{then} $F\gets F\cup\{c\}$}
\astep{1}{Optionally extend $P$ using the updated $\mathcal H$}
\astep{0}{\textbf{return} $F$\hfill Eq.~\eqref{eq:fixed}}
\smallskip
\textbf{Stage 1. Independent component exploration}\par
\astep{0}{\textbf{for each} $b\in\mathcal B$ \textbf{do}}
\astep{1}{$h\gets h_0$}
\astep{1}{\textbf{repeat}}
\astep{2}{$A\gets\textsc{Round}(h,b,\varnothing)$}
\astep{2}{$h\gets\textsc{Best}_D(A\cup\{h\})$\hfill Eq.~\eqref{eq:promotion}}
\astep{1}{\textbf{until} the branch stopping rule holds}
\astep{0}{$K\gets\textsc{Distill}(\mathcal H)$ \anote{skill and code references}}
\smallskip
\textbf{Stage 2. Harness evolution with fresh-task~validation}\par
\astep{0}{$h\gets h_0$}
\astep{0}{\textbf{for} $t=1,\ldots,15$ \textbf{do}}
\astep{1}{$F\gets\textsc{Round}(h,\text{full harness},K)$, \quad $A\gets\varnothing$}
\astep{1}{\textbf{for each} $c\in F$ \textbf{do}}
\astep{2}{$R\gets\textsc{Repairs}(c,h,D)$}
\astep{2}{\textbf{if} $R=\varnothing$ \textbf{then continue}}
\astep{2}{$(V_s,V_d)\gets\textsc{AuthorAndReview}(R)$}
\astep{2}{Evaluate both $h$ and $c$ on each of $V_s$ and $V_d$}
\astep{2}{\textbf{if} Eq.~\eqref{eq:validation} holds \textbf{then} $A\gets A\cup\{c\}$}
\astep{1}{$h\gets\textsc{Best}_D(A\cup\{h\})$\hfill Eq.~\eqref{eq:promotion}}
\astep{0}{\textbf{return} $h$}
\tabularnewline
\bottomrule
\end{tabular}
\caption{Two-stage harness evolution~in~VideoAHE}
\label{alg:videoahe}
\end{algorithm}

\paragraph{Diagnosis, proposal and evaluation.}
Algorithm~\ref{alg:videoahe} extends the search loop of Meta-Harness~\citep{lee2026metaharness}.
We evaluate the seed $h_0$ on the fixed set $D$ and store its code, per-question scores $u$ and execution traces $\tau$ on disk.
To diagnose a failure of the current parent $h$, the proposer searches this history $\mathcal H$ for related successes and failures.
For instance, if the correct clip never reaches the shortlist, changing the reranker alone cannot recover it.

The proposer suggests competing revisions to $h$ and predicts how each will change the traces. We implement each revision $c$, run it on $D$ with the frozen MLLM and append $(c,u_c,\tau_c)$ to $\mathcal H$. Even rejected trials guide later proposals.

\paragraph{Open-world exploration.}
To find mechanisms absent from $\mathcal H$, the proposer searches the web in \emph{every round of both stages}. It studies the code and ablations of strong hand-designed harnesses and can introduce new tools or frozen encoders.

\paragraph{Comparing revisions.}
For question answering and retrieval, $u_i(h)$ indicates a correct choice or a positive clip ranked first.
For grounding, it is the best temporal IoU for one requested interval or the mean paired IoU when both are required.
For the candidates $C$ tested against $h$, we define the gain on a set $X$ and the subset $F$ that passes on $D$ as
\begin{align}
\Delta_X(c,h)&=\frac{1}{|X|}\sum_{i\in X}\bigl(u_i(c)-u_i(h)\bigr), \label{eq:gain}\\
F&=\{c\in C:\Delta_D(c,h)\geq 0.005\}. \label{eq:fixed}
\end{align}
On 400 questions, the threshold is two net additional hits or a gain of 0.5 percentage points in grounding mIoU.

\paragraph{Component exploration.}
Sampling more frames may mask a poor relevance scorer. We start each branch from $h_0$ and isolate one decision, such as event retrieval or boundary estimation. Including capabilities absent from the seed gives seven branches for question answering and six each for grounding and retrieval.
Each branch runs three rounds. A promotion in round three extends it until two consecutive rounds yield no promotion.
The proposer distills what worked and what failed into a \emph{skill} $K$ linking each trial to its code.

\paragraph{Harness evolution.}
Two changes that each improve the seed may recover the same evidence or interfere with each other.
We restart from $h_0$ and let the proposer use $K$ and the code to combine, replace or discard mechanisms over 15 rounds.
Repeated use of $D$ can favor changes tailored to a few questions. We therefore test each gain on fresh questions.

\paragraph{Fresh-task validation.}
For each $c\in F$, we identify the questions it repairs.
These include new hits and retained grounding hits whose IoU increases by at least $0.20$ (the lower IoU when both intervals are required).
Regressions affect the score but trigger no new questions.

The questioner writes one pair of fresh questions for each repair and repeats this step for all repairs until the batch contains at least ten questions.

We rewrite the query on the \emph{same evidence} ($V_s$). For question answering, we ask about a different fact in the same frames, rewrite all four options and change the answer and its position.
Grounding keeps the target intervals and retrieval keeps all clip judgments.

For \emph{similar evidence} ($V_d$), a new query targets a distinct event in the same or another video. We match the reasoning in question answering and the event phase and interval count in grounding. Retrieval requires disjoint positives and new judgments of hard negatives. An independent reviewer checks that the new event requires the same visual distinction and rules out replays.

We run $h$ and $c$ on each set $X\in\{V_s,V_d\}$ and require
\begin{equation}
\label{eq:validation}
\Delta_X(c,h)\geq
\begin{cases}
0.005 & \text{for grounding},\\
1/|X| & \text{otherwise}.
\end{cases}
\end{equation}
The proposer sees only aggregate validation scores. The fresh questions and their traces stay outside $\mathcal H$.

\paragraph{Promotion.}
In exploration, the eligible set is $A=F$. In evolution, $A$ contains only candidates in $F$ that repair at least one question and pass both fresh tests. Since fresh sets vary across candidates, we rank on the common set $D$,
\begin{equation}
\label{eq:promotion}
h_{\mathrm{next}}=\textsc{Best}_D(A\cup\{h\})
=\underset{g\in A\cup\{h\}}{\arg\max}\;\Delta_D(g,h).
\end{equation}
If no candidate qualifies, the parent remains unchanged.

%% file: sections/experiments.tex
\section{Experiments}
\label{sec:experiments}

\makeatletter
\DeclareRobustCommand{\vaheAppendix}[1]{%
  \@ifundefined{r@app:#1}{}{\space(Appendix~\ref{app:#1})}}
\makeatother

We ask whether a harness evolved on automatically generated questions transfers to unseen benchmarks, how much of its gain a larger input budget can explain, and which parts of the search procedure matter most.

\subsection{Experimental Setup}
\label{sec:exp_setup}
\label{sec:exp_procedure}

We start from Adaptive Keyframe Sampling (AKS)~\citep{tang2025aks} for video question answering, Retrieve-then-Ground~\citep{seo2026extremewhen} for temporal grounding, and CLIP4Clip~\citep{luo2021clip4clip} with ViC-style grid reranking~\citep{eltahir2026vic} for text-to-video retrieval\vaheAppendix{baselines}.
GPT-6.2-Sol generates and reviews questions in separate contexts and proposes revisions. Qwen3.5-9B executes the harnesses. All weights remain frozen.
We explore each component for at least three rounds, selecting revisions using only the 400 fixed questions per task.
We then restart from the seed for 15 rounds of evolution.
In this stage, a candidate must meet the fixed-set gain threshold, repair at least one item, and pass both fresh tests (Algorithm~\ref{alg:videoahe}).

We use three benchmarks per task\vaheAppendix{benchmarks}. Within each benchmark, VideoAHE and the original and budget-matched seeds receive the same queries. We report accuracy for question answering, mIoU and Recall@1 at IoU~0.5 for grounding, and Recall@$K$ for retrieval.
Published results use varying protocols\vaheAppendix{comparisons}.

\providecommand{\denseTable}{\small}
\providecommand{\tableBody}{\small}
\definecolor{vaheGainGreen}{RGB}{0,135,66}
\newcommand{\vaheGainText}[1]{\kern.08em\raisebox{-.22em}{\normalfont\scriptsize\textcolor{vaheGainGreen}{+#1}}}
\newcommand{\vaheGain}[1]{\makebox[0pt][l]{\vaheGainText{#1}}}
\newlength{\vaheMethodWidth}
\newlength{\vaheMetricWidth}
\newcommand{\vaheColumns}[1]{%
  \setlength{\vaheMethodWidth}{\dimexpr\linewidth/3-2\tabcolsep\relax}%
  \setlength{\vaheMetricWidth}{\dimexpr(\linewidth-\linewidth/3)/#1-2\tabcolsep\relax}%
  \setlength{\aboverulesep}{.26ex}%
  \setlength{\belowrulesep}{.3ex}%
  \renewcommand{\arraystretch}{1.23}%
}
\makeatletter
\newcommand{\vaheShade}{%
  \makebox[0pt][l]{\hspace*{-\tabcolsep}%
    \color[RGB]{238,235,250}%
    \rule[-\dp\@arstrutbox]{\linewidth}{\dimexpr\ht\@arstrutbox+\dp\@arstrutbox\relax}}%
  \ignorespaces}
\makeatother

\begin{table*}[!t]
\centering
\denseTable
\setlength{\tabcolsep}{3pt}
\vaheColumns{3}
\addtolength{\vaheMethodWidth}{6.3pt}
\addtolength{\vaheMetricWidth}{-2.1pt}
\begin{tabular}{W{l}{\vaheMethodWidth}*{3}{w{c}{\vaheMetricWidth}}}
\toprule
\textbf{Method/Model} & \textbf{LVBench} & \textbf{Video-MME} & \textbf{MLVU} \\
\midrule
\multicolumn{4}{l}{\emph{Proprietary models}} \\
GPT-4o~\citep{wang2025avp} & 48.9 & 71.9 & 64.6 \\
Gemini 2.5 Flash~\citep{wang2025avp} & 56.7 & \textbf{74.2} & --- \\
\midrule
\multicolumn{4}{l}{\emph{Selected open-weight models}} \\
Qwen3-VL-8B~\citep{huang2026forte} & 41.0 & 67.7 & 73.2\makebox[0pt][l]{$^{\ddagger}$} \\
Qwen3-VL-30B-A3B~\citep{qwen2026small} & \textbf{59.2} & \underline{73.3} & \textbf{78.9} \\
\midrule
\multicolumn{4}{l}{\emph{Hand-designed harnesses}} \\
VideoAgent$^{\dagger}$~\citep{wang2024videoagent} & 29.3 & --- & --- \\
VideoTree$^{\dagger}$~\citep{wang2025videotree} & 28.8 & 60.6 & 60.4 \\
VCA~\citep{yang2025vca} & 41.3 & --- & --- \\
BOLT~\citep{huang2026forte} & 49.2 & 69.4 & --- \\
AdaAlloc~\citep{an2026adaalloc} & 56.6 & 70.7 & \underline{77.2} \\
FORTE~\citep{huang2026forte} & 50.7 & 69.9 & --- \\
VideoLucy~\citep{zuo2025videolucy} & \underline{58.8} & 72.5 & 76.1 \\
\midrule
\multicolumn{4}{l}{\emph{Self-evolving methods}} \\
VideoHarness-RSI~\citep{xu2026videoharnessrsi} & 54.8 & 67.5 & --- \\
VHarness-SRSI~\citep{lin2026vharnesssrsi} & --- & $70.1\pm1.0$ & --- \\
\midrule
Seed & 49.8 & 67.3 & 67.5 \\
\vaheShade
VideoAHE & 56.8\vaheGain{7.0} & 71.3\vaheGain{4.0} & 72.7\vaheGain{5.2} \\
\bottomrule
\end{tabular}
\caption{\textbf{Video question answering accuracy (\%).}
In Tables~\ref{tab:main_question_answering}--\ref{tab:main_retrieval}, \textbf{bold} and \underline{underlining} mark first and second place per column. Green subscripts show gains over the seed in percentage points, computed before rounding. A dash indicates no comparable score.
MLVU reports mean accuracy across seven multiple-choice tasks (M-Avg). GPT-4o's M-Avg comes from \citet{zhou2025mlvu}.
$^{\dagger}$LVBench scores come from \citet{yang2025vca} and VideoTree's Video-MME score from \citet{wang2025avp}.
$^{\ddagger}$Qwen3-VL-8B uses uniform sampling at the same 32K visual-token budget as AdaAlloc on MLVU-Dev~\citep{an2026adaalloc}.}
\label{tab:main_question_answering}
\end{table*}

\begin{table*}[!t]
\centering
\denseTable
\setlength{\tabcolsep}{3pt}
\vaheColumns{6}
\begin{tabular}{W{l}{\vaheMethodWidth}*{6}{w{c}{\vaheMetricWidth}}}
\toprule
& \multicolumn{2}{c}{\textbf{ExtremeWhenBench}} & \multicolumn{2}{c}{\textbf{MomentSeeker}} & \multicolumn{2}{c}{\textbf{Ego4D-NLQ}} \\
\cmidrule(lr){2-3}\cmidrule(lr){4-5}\cmidrule(lr){6-7}
\textbf{Method/Model} & mIoU & R@1 & mIoU & R@1 & mIoU & R@1 \\
\midrule
\multicolumn{7}{l}{\emph{Selected open-weight models}} \\
InternVL3.5-8B~\citep{jia2026coevowhen} & 0.5 & 0.2 & --- & --- & --- & --- \\
Qwen3-VL-8B~\citep{zhu2026timelens2} & --- & --- & 9.8 & 9.4 & 5.3 & 4.8 \\
Qwen3-VL-30B-A3B~\citep{zhu2026timelens2} & --- & --- & 22.6 & 19.6 & 11.5 & 10.4 \\
InternVideo3-8B~\citep{zhu2026timelens2} & --- & --- & 19.3 & 17.9 & 8.6 & 7.3 \\
TimeLens-8B~\citep{zhu2026timelens2} & --- & --- & 21.9 & 20.4 & \textbf{15.7} & \textbf{14.6} \\
\midrule
\multicolumn{7}{l}{\emph{Hand-designed harnesses}} \\
VideoMind-7B~\citep{jia2026coevowhen} & 2.2 & 0.0 & --- & --- & --- & --- \\
Movie RAG + AWS~\citep{kim2026confusable} & --- & --- & \textbf{24.8} & \underline{20.8} & --- & --- \\
HiTeA~\citep{xu2026hitea} & --- & --- & --- & --- & 8.1 & 6.0 \\
\midrule
\multicolumn{7}{l}{\emph{Self-evolving methods}} \\
\multicolumn{7}{l}{CoEvoWhen~\citep{jia2026coevowhen}} \\
\quad --\,Qwen3.5-9B & 12.5 & 11.7 & --- & --- & --- & --- \\
\quad --\,Qwen3.5-27B & 26.4 & 27.9 & --- & --- & --- & --- \\
VHarness-SRSI~\citep{lin2026vharnesssrsi} & --- & --- & $23.0\pm0.7$ & --- & --- & --- \\
\midrule
Seed & \underline{34.2} & \underline{35.5} & 19.9 & 18.3 & 8.2 & 6.7 \\
\vaheShade
VideoAHE & \textbf{36.9}\vaheGain{2.7} & \textbf{39.0}\vaheGain{3.5} & \underline{23.7}\vaheGain{3.8} & \textbf{22.6}\vaheGain{4.3} & \underline{12.5}\vaheGain{4.3} & \underline{11.4}\vaheGain{4.7} \\
\bottomrule
\end{tabular}
\caption{\textbf{Temporal grounding.} mIoU and Recall@1 at IoU~0.5 (\%). Movie RAG + AWS uses a Qwen3.6-27B verifier. On MomentSeeker, VHarness-SRSI uses 739 text queries and VideoAHE uses 1,000\vaheAppendix{comparisons}. Dashes mark missing scores.}
\label{tab:main_grounding}
\end{table*}

\begin{table*}[!t]
\centering
\denseTable
\setlength{\tabcolsep}{1.5pt}
\vaheColumns{9}
\begin{tabular}{W{l}{\vaheMethodWidth}*{9}{w{c}{\vaheMetricWidth}<{\kern1em}}}
\toprule
& \multicolumn{3}{c}{\textbf{MSR-VTT}} & \multicolumn{3}{c}{\textbf{DiDeMo}} & \multicolumn{3}{c}{\textbf{ActivityNet Captions}} \\
\cmidrule(lr){2-4}\cmidrule(lr){5-7}\cmidrule(lr){8-10}
\textbf{Method/Model} & R@1 & R@5 & R@10 & R@1 & R@5 & R@10 & R@1 & R@5 & R@10 \\
\midrule
\multicolumn{10}{l}{\emph{Selected open-weight models}} \\
InternVideo~\citep{opengvlabInternVideo} & 40.0 & 65.3 & 74.1 & 31.5 & 57.6 & 68.2 & 30.7 & 57.4 & 70.2 \\
Singularity~\citep{lei2023singularity} & 34.0 & 56.7 & 66.7 & 37.1 & 61.7 & 69.9 & 30.6 & 55.6 & 66.9 \\
UMT-L~\citep{li2023umt} & 40.7 & 63.4 & 71.8 & 48.6 & \underline{72.9} & 79.0 & 41.9 & \underline{68.9} & \underline{80.3} \\
VideoMamba-M~\citep{li2024videomamba} & 35.6 & 58.1 & 69.5 & 43.1 & 68.1 & 77.7 & 41.0 & 67.5 & 77.8 \\
InternVideo2$_{\mathrm{s2}}$-1B~\citep{wang2024internvideo2} & \underline{51.9} & \underline{75.3} & \textbf{82.5} & \textbf{57.0} & \textbf{80.0} & \textbf{85.1} & \textbf{60.4} & \textbf{83.9} & \textbf{90.8} \\
\midrule
\multicolumn{10}{l}{\emph{Hand-designed harnesses}} \\
VRAgent~\citep{shah2026vragent} & 36.1 & 57.0 & 67.4 & 31.3 & 52.4 & 63.7 & --- & --- & --- \\
\midrule
Seed & 49.8 & 69.9 & 74.9 & 42.2 & 63.6 & 73.6 & 34.8 & 56.4 & 68.3 \\
\vaheShade
VideoAHE & \textbf{56.7}\vaheGain{6.9} & \textbf{75.8}\vaheGain{5.9} & \underline{80.9}\vaheGain{6.0} & \underline{50.4}\vaheGain{8.2} & 71.1\vaheGain{7.6} & \underline{80.4}\vaheGain{6.8} & \underline{42.6}\vaheGain{7.8} & 63.9\vaheGain{7.5} & 75.0\vaheGain{6.7} \\
\bottomrule
\end{tabular}
\caption{\textbf{Text-to-video retrieval.} Recall@$K$ (\%). Gallery sizes vary across studies\vaheAppendix{comparisons}. Dashes mark missing scores.}
\label{tab:main_retrieval}
\end{table*}

\begin{figure*}[!t]
\centering
\includegraphics[width=\textwidth]{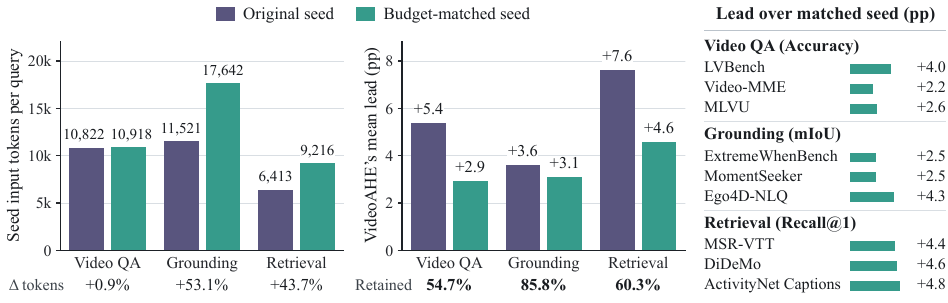}
\caption{\textbf{VideoAHE retains over half of its lead on each task after budget matching.} We divide the mean gain over the matched seed by the mean gain over the original seed, weighting the three benchmarks equally and rounding only the final ratio.}
\label{fig:budget}
\end{figure*}

\begin{figure*}[t]
\centering
\begin{minipage}[t]{0.316\textwidth}
\centering
\includegraphics[width=\linewidth]{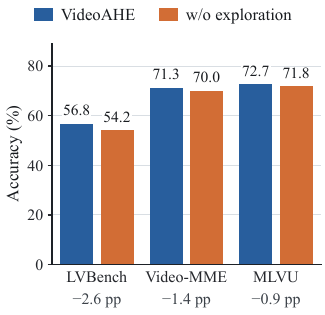}
\caption{Skipping exploration lowers accuracy most on LVBench.}
\label{fig:ablation_exploration}
\end{minipage}\hfill
\begin{minipage}[t]{0.316\textwidth}
\centering
\includegraphics[width=\linewidth]{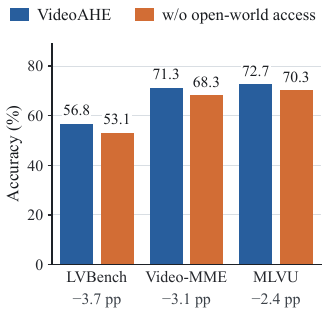}
\caption{Removing external resources gives the largest accuracy drop on each benchmark.}
\label{fig:ablation_open_world}
\end{minipage}\hfill
\begin{minipage}[t]{0.316\textwidth}
\centering
\includegraphics[width=\linewidth]{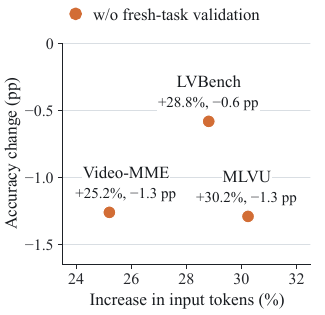}
\caption{Without fresh validation, input length rises and accuracy falls.}
\label{fig:ablation_validation}
\end{minipage}
\end{figure*}

\subsection{Main Results}
\label{sec:main_results}

We evaluate each evolved harness unchanged on three external benchmarks whose questions played no role in proposing or selecting revisions.
VideoAHE outperforms its seed on all nine benchmarks (\cref{tab:main_question_answering,tab:main_grounding,tab:main_retrieval}).
With equal weight per benchmark, the gains average 5.4 percentage points in question answering accuracy, 3.6 in grounding mIoU, and 7.6 in retrieval Recall@1.

Accuracy improves most on LVBench, rising from 49.8\% with AKS to 56.8\% with VideoAHE across all 1,549 questions.
Both grounding metrics improve most on Ego4D-NLQ, where mIoU rises by 4.3 points and Recall@1 by 4.7.
Although we select retrieval revisions using Recall@1 alone, Recall@10 also rises by 6.0--6.8 points. Reordering the same ten videos would leave Recall@10 unchanged, so the harness must bring additional targets into the top ten.

\subsection{Inference Cost and Budget Matching}
\label{sec:budget}

To test how much of VideoAHE's gain comes from additional evidence, we increase each seed's input budget while keeping VideoAHE fixed.
We sum visual and text input tokens across all executor calls per query, then average over queries.
AKS selects more frames, Retrieve-then-Ground samples each window more densely, and the retrieval seed reranks a longer shortlist.
For each task, we choose the setting closest to VideoAHE's mean input count on the 400 fixed queries and use it unchanged on all three benchmarks.
We match only mean input length. The number of calls and retrieval costs can still differ.

The matched seeds use 1.6--3.0\% fewer input tokens per query than VideoAHE\vaheAppendix{budget}.
On MLVU-Dev, increasing the frame budget raises AKS from 67.5\% to 70.1\% M-Avg, leaving a 2.6-point gap to VideoAHE.
Across the three question answering benchmarks, VideoAHE retains 54.7\% of its lead, with the mean gain falling from 5.4 to 2.9 percentage points (\cref{fig:budget}).
The mean lead in retrieval Recall@1 falls from 7.6 to 4.6 points. In grounding, denser sampling increases the seed's mean input by 53.1\% but closes only 14.2\% of the gap, leaving a 3.1-point lead in mIoU.

\subsection{Ablation Studies}
\label{sec:ablations}

We remove one component at a time and evolve each variant from AKS with the same frozen executor. We evaluate all variants on the same questions and report seven-task M-Avg on MLVU-Dev.

\paragraph{Exploration.}
Skipping exploration removes the skills and candidate code produced by prior component tests. The proposer can still consult external resources during evolution.
Accuracy falls by 2.6 points on LVBench, 1.4 on Video-MME, and 0.9 on MLVU-Dev, for a mean loss of 1.6 points (\cref{fig:ablation_exploration}).
The loss accounts for 37.1\% of VideoAHE's gain over AKS on LVBench and 17.3\% on MLVU-Dev.

\paragraph{Open-world interaction.}
We keep both stages and block access to external papers, code, and tools throughout the search.
Accuracy drops by 3.7 points on LVBench, 3.1 on Video-MME, and 2.4 on MLVU-Dev (\cref{fig:ablation_open_world}).
The mean loss of 3.0 points is nearly twice the loss from skipping exploration. Even with both stages, the harness evolved without external resources trails the one that skips exploration by 1.1--1.7 points. Because we block access during both stages, we cannot isolate the contribution of external resources to each stage. For example, the proposer could use a paper to identify a sampling strategy during exploration or consult its implementation to refine that strategy during evolution.

\paragraph{Fresh-task validation.}
Selecting revisions on the fixed questions alone raises accuracy on those questions. External accuracy falls by 0.6 points on LVBench and 1.3 on Video-MME. On MLVU-Dev, mean input length rises from 11,265.0 to 14,671.0 tokens per query, while M-Avg falls from 72.7\% to 71.4\%.
Across benchmarks, the mean loss is 1.0 point even as input length grows by 25.2--30.2\% (\cref{fig:ablation_validation}). The loss erases 8.3\% of the gain over AKS on LVBench, 31.5\% on Video-MME, and 25.0\% on MLVU-Dev. Repeated selection on the same questions can favor revisions that fail to transfer.

\subsection{Further Studies}
\label{sec:further_studies}

To test whether VideoAHE's gains generalize across models, we vary one model at a time.
We replace the Qwen3.5-9B executor with Qwen3.5-35B-A3B or the GPT-6.2-Sol proposer with Opus~5.
We will report per-benchmark gains over the respective seeds for both configurations in an appendix to a future version of this paper.

%% file: sections/conclusion.tex
\section{Conclusion}
\label{sec:conclusion}

VideoAHE evolves harnesses around a frozen MLLM for video question answering, temporal grounding, and retrieval.
Using tasks generated from unannotated videos, it explores individual components with open-world resources before revising the full harness.
Fresh questions test each gain on the original evidence and on a similar event.
The evolved harnesses outperform their seeds on all nine external benchmarks at comparable input-token budgets.

%% file: sections/limitations.tex
\section*{Limitations}

Using the same model to generate and review questions may cause both passes to overlook valid alternative answers. Fresh questions may repeatedly test the same skill, while regressions lower the fixed-set score without triggering fresh questions. We use one seed per task and the same proposer and executor across tasks, so gains may vary with other harnesses or models. Finally, matching the mean number of input tokens per query does not guarantee comparable latency or total computation.